\documentclass{article}

\usepackage[preprint]{cs224r_2025}
\usepackage[utf8]{inputenc} 
\usepackage[T1]{fontenc}    
\usepackage{hyperref}       
\usepackage{url}            
\usepackage{booktabs}       
\usepackage{amsfonts}       
\usepackage{nicefrac}       
\usepackage{microtype}      
\usepackage{xcolor}         
\usepackage{amsmath}
\usepackage{graphicx}       
\usepackage{lipsum}         
\usepackage{subcaption}
\usepackage{tcolorbox}
\usepackage{comment}

\title{Adaptive Curriculum Learning with Difficulty-Conditioned Entropy
Regularization for RL Fine-Tuning of Large Language Models}

\author{%
  Mahmoud Elgenedy \\
  Department of Computer Science\\
  Stanford University\\
  \texttt{melgened@stanford.edu} \\
}

\begin{document}

\maketitle

\begin{abstract}
Reinforcement learning (RL) fine-tuning has been shown to significantly improve reasoning capabilities of large language models (LLMs). However, during early training stages of hard tasks, base model rarely solves a problem and reward signal becomes very sparse, making early-stage RL optimization challenging and very inefficient. In addition, using a flat entropy regularization to encourage exploration for hard tasks is suboptimal. In particular, flat entropy
introduces unnecessary exploration noise on easy problems (largely deterministic) while
providing insufficient exploration on hard problems where diverse solutions are most needed.
To solve such problems, we propose combining adaptive curriculum RL training with difficulty based entropy regularization to enhance Reinforce Leave-One-Out (RLOO) algorithm. Specifically, adaptively increasing curriculum complexity based on training accuracy allows the model to warm up fast on easier examples to reach acceptable accuracy, then gradually transition toward more difficult reasoning tasks. In addition,
difficulty-conditioned entropy regularization encourages more exploration for difficult examples while avoids unnecessary exploration noise for easier ones.
For the Countdown arithmetic reasoning, our proposed combined technique achieves up to 44.7\% and 51.2\% pass@1 on medium and hard difficulty questions respectively, outperforms best settings of flat entropy baselines, while preserving performance at pass@16 knowledge ceiling. In other words, baseline flat entropy tuning can either help with reliability or knowledge ceiling, while our proposed algorithm is shown to enhance reliability while maintaining knowledge ceiling. We also observe smoother training dynamics and better generalization with curriculum learning, especially with an extended intermediate difficulty stage. Our results highlight that complementing RL fine-tuning with adaptive curriculum and difficulty-based exploration yields more robust and efficient training.
\end{abstract}

\section{Introduction}

LLMs develop broad linguistic knowledge through pretraining on massive text data. However, pretraining alone is not enough to achieve high accuracy on task-specific applications. Pretraining teaches the model the statistical structure of language (predict next token), but does not teach how to reason through a problem or produce a correct answer of a question. To bridge this gap, post-training phase is required to fine-tune the model to task-relevant feedback which helps direct the model behavior toward the desired capability \cite{zhang2025instructiontuninglargelanguage, jiang2026supervisedfinetuningversusreinforcement}.

Two main methodologies dominate post-training, namely, Supervised Fine-Tuning (SFT) and Reinforcement Learning (RL). SFT maximizes the likelihood of tokens on curated demonstrations. However, since SFT is imitative, the model performance is limited by the quality of the training data and may suffer overfitting. On the other hand, RL overcomes SFT limitation by optimizing a reward signal, allowing the model to discover new solutions through exploration rather than imitation \cite{guo2025deepseek, jaech2024openai}. In practice, SFT is applied first to establish a base capable model, then RL is used to push beyond the demonstration ceiling. In other words, RL enables LLMs to improve reasoning through self‑evolution with reduced reliance on human annotations \cite{guo2025deepseek}.

\begin{figure}
    \centering
    \includegraphics[width=1\linewidth]{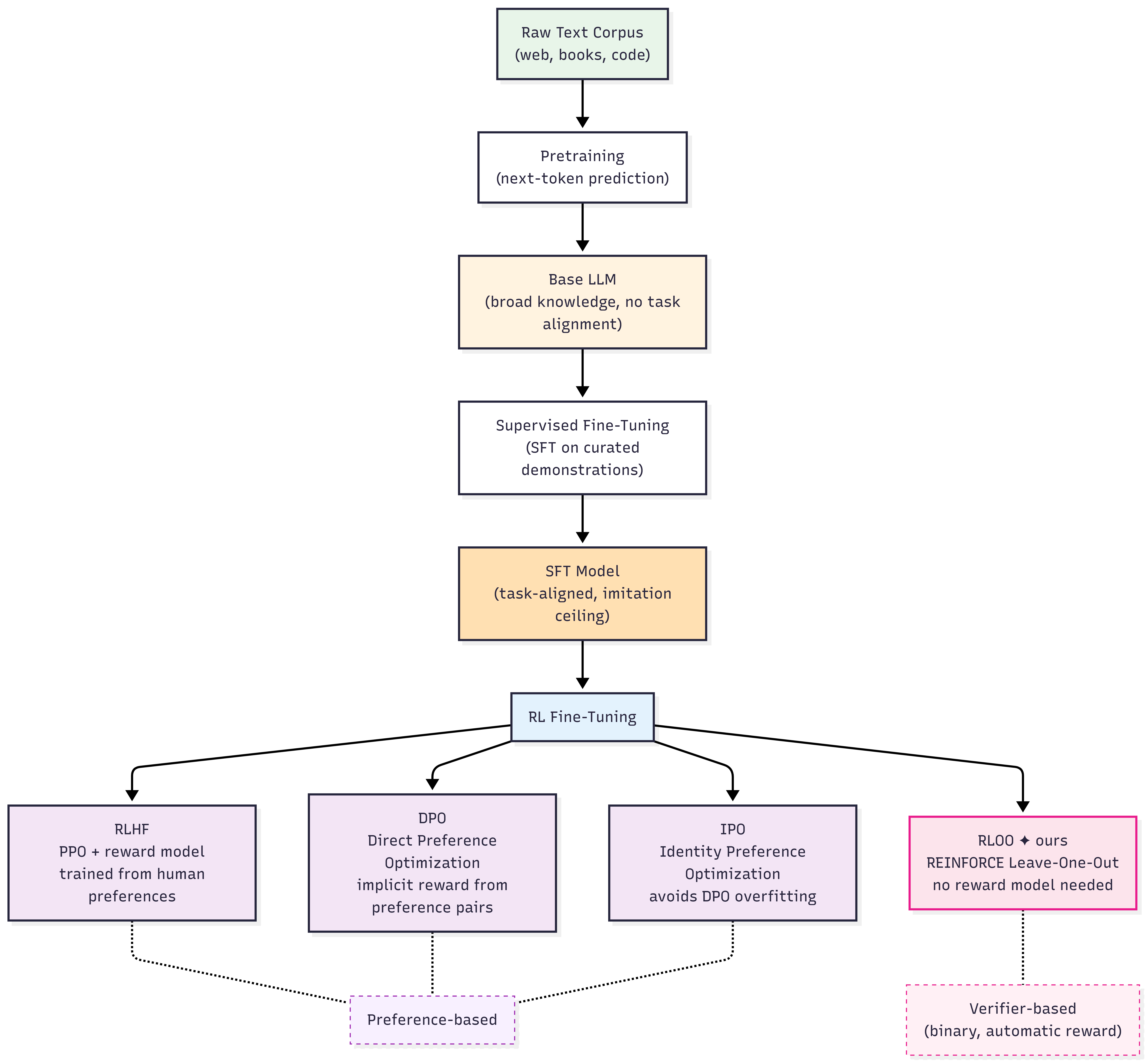}
    \caption{LLM Post-Training Pipeline}
    \label{fig:llm_post_traini}
\end{figure}

In the context of RL fine-tuning, two paradigms are investigated in literature dependent on how reward is defined. When ground-truth reward is hard to specify but responses can be ranked, preference-based methods are used. This includes traditional Proximal Policy Optimization PPO with an explicit reward model (RLHF) \cite{rlhf}, and implicit reward approaches such as Direct Preference Optimization DPO \cite{rafailov2024directpreferenceoptimizationlanguage} and Identity Preference Optimization IPO \cite{azar2024general}. When reward is binary and verifiable, as in math or code reasoning, verifier-based methods such as Reinforce Leave-One-Out RLOO \cite{ahmadian2024back} apply policy gradients directly without any reward model. Figure \ref{fig:llm_post_traini} illustrates the full pipeline, from pretraining through SFT to the four main RL fine-tuning algorithms. 

However, RL training for LLMs introduces several challenges. For instance, in arithmetic reasoning as tasks vary in difficulty, hard tasks where the base model struggles to solve (early in training stages), result in sparse reward signals that slow down training and prevent effective optimization. Moreover, to encourage exploration, using a flat entropy regularization regardless of task difficulty is inefficient, as hard tasks require more exploration while easy tasks are more deterministic and should avoid exploration noise. Our work builds on RLOO in the verifier-based setting, extending it with adaptive curriculum scheduling and difficulty-conditioned entropy regularization.

\section{Related Work}
Adaptive Curriculum RL for LLMs, where training examples are gradually shifted from easy to hard, is one of the promising ideas to enhance sample efficiency and improve optimization process. A variety of researches explored different ideas on the difficulty switching mechanism. For instance, \cite{bercovich2025llama,team2025kimi}, proposed simple switching based on number of training steps. Moreover, \cite{parashar2025curriculum} proposed the Easy‑to‑Hard (E2H) learner, which employs a probabilistic scheduler that gradually shifts focus from easy to hard. More advanced approaches introduce automatic curriculum learning methods that concurrently learn a curriculum policy during RL fine‑tuning, such as Self‑Evolving Curriculum (SEC) \cite{chen2025self}. In addition, SOAR \cite{sundaram2026teaching}, a self‑improvement framework, proposes a teacher–student setup in which a teacher copy of the model generates synthetic problems for a student copy and is rewarded based on the student’s improvement on a small set of hard problems.

Another direction of enhancement, entropy regularization has been widely used to encourage exploration during RL fine‑tuning of LLMs \cite{cui2025entropy,wang2025arbitrary,wang2025beyond}. However, applying uniform entropy regularization across all training examples encourages long‑form reasoning regardless of task difficulty, which is suboptimal and introduces unnecessary noise for easy examples that are largely deterministic and do not require extensive exploration. To address this limitation, adaptive entropy regularization conditions the strength of exploration on the difficulty of training examples, hence balancing increased exploration for hard examples with stronger exploitation for easier ones. Several works have explored adaptive entropy regularization in the context of RL fine‑tuning for LLMs, including \cite{zhang2025rediscovering,chen2025ares,luo2026compress}.

In this proposal, for the application of countdown arithmetic reasoning \cite{gandhi2024streamsearchsoslearning}, we investigate the combination of adaptive curriculum learning together with difficulty‑conditioned entropy regularization. To the best of our knowledge, this combined approach has not been previously studied in the context of RL fine‑tuning for LLMs. The proposed method aims to improve sample efficiency by gradually increasing training difficulty, while jointly enabling harder examples to benefit from increased exploration through variable entropy difficulty‑based regularization.
\section{Method}

Our method enhances base RLOO algorithm with two key components: an adaptive three-stage curriculum learning
and difficulty-conditioned entropy regularization.

\subsection{Base Model and Dataset}

We use \textbf{Qwen2.5-0.5B}\cite{qwen2.5} as our base model, starting from a fine-tuned checkpoint via SFT on Countdown demonstrations\cite{asingh15_qwen_sft_countdown}, which provides a capable initialization for RL training. Our task is the \textbf{Countdown problem}~\cite{asingh15_countdown_3to4}, where the model is given a set of 3 or 4 numbers and required to reach a target value using basic arithmetic operations. The reward is 1 if the expression is correct, 0 otherwise.

\subsection{Basic RLOO}

In the basic RLOO algorithm \cite{ahmadian2024back}, we sample $k$ responses $y^{(1)}, \ldots, y^{(k)} \sim \pi_\theta(\cdot \mid x)$ and compute the RLOO for each sample by subtracting the average reward of the other samples from its reward (a baseline to reduce variance of samples). This advantage is used to scale the policy gradient $\nabla \log \pi_\theta(y^{(i)} \mid x)$. When samples are computed from a different behavior policy $\mu$, we correct for this mismatch using importance weights. The objective can be written as,
\[
\mathcal{L}_{\text{PG}} =
\frac{1}{k}\sum_{i=1}^{k}w(y^{(i)}, x)
A_{\text{RLOO}}^{(i)}
\nabla \log \pi_\theta(y^{(i)} \mid x),
\quad
y^{(1)}, \ldots, y^{(k)} \overset{\text{i.i.d.}}{\sim} \pi_\theta(\cdot \mid x)
\]

\[
\text{where}\quad
A_{\text{RLOO}}^{(i)}
=
R(y^{(i)}, x)
-
\frac{1}{k-1}\sum_{j \neq i} R(y^{(j)}, x)
\]

\[
w(y, x) =
\exp\!\left(
\log \pi_\theta(y \mid x) - \log \mu(y \mid x)
\right)
\]

The final objective includes a KL (Kullback-Leibler) term to keep the policy close to a reference policy and an entropy term to encourage exploration.

\[
\mathcal{L}
=
\mathcal{L}_{\text{PG}}
+
\lambda_{\text{KL}} \, \mathcal{L}_{\text{KL}}
-
\lambda_H \, \mathcal{L}_H
\]

\[
\mathcal{L}_{\text{KL}}
=
\frac{1}{k}\sum_{i=1}^{k}
\left(
\log \pi_\theta(y^{(i)} \mid x)
-
\log \pi_{\text{ref}}(y^{(i)} \mid x)
\right)
\]

$$\mathcal{L}_H = -\frac{1}{k}\sum_{i=1}^{k}\frac{1}{|y^{(i)}|}\sum_{t}\sum_{v} \pi_\theta(v \mid x, y^{(i)}{<t})\log \pi\theta(v \mid x, y^{(i)}_{<t})$$

Finally, the RLOO Roll-out accuracy is computed as,
$${Acc}_\text{rollout} = \frac{1}{k}\sum_{i=1}^{k} \mathbf{1}\left[R(y^{(i)}, x) = 1\right]$$

Training parameters are summarized in following Table,

\begin{table}[h]
\centering
\begin{tabular}{ll}
\hline
\textbf{Hyperparameter} & \textbf{Value} \\
\hline
Base model & asingh15/qwen-sft-countdown-defaultproj \\
Optimizer & AdamW \\
Learning rate & $1 \times 10^{-5}$ \\
Gradient clipping & False \\
Training steps & $100$ \\
Batch size & $128$ \\
Gradient accumulation steps & $128$ \\
Group size $k$ & $8$ \\
Entropy coefficient $\lambda_H$ & $0.001$ \\
KL coefficient $\lambda_\text{KL}$ & $0.001$ \\
\hline
\end{tabular}
\caption{RLOO training hyperparameters.}
\label{tab:rloo_hyperparams}
\end{table}

\subsection{Adaptive Curriculum Scheduling}
We split the training dataset into three difficulty levels: \textbf{easy} (3-number problems), 
\textbf{medium} (4-number problems with target $\leq 55$), and \textbf{hard} (4-number problems 
with target $> 55$), where 55 is the median target value across all 4-number problems, to have 
roughly balanced medium and hard pools. Moreover, training is divided into three stages by difficulty, initially (Stage~1), training uses only easy problems, allowing the model to quickly learn a capable baseline policy for easy tasks. Next, when easy-task smoothed accuracy reaches a predefined accuracy threshold of 70\% (after at least 10 steps, measured over a 10-step window), Stage~2 starts with blending medium-difficulty examples. Finally, when medium smoothed accuracy exceeds threshold $\tau_2$ (after at least 30 steps, measured over a 30-step smoothing window), Stage~3 starts mixing hard examples. Table \ref{tab:curriculum_stages} summarizes the curriculum stages and transition conditions.

Curriculum stage transitions are triggered by a rolling-window smoothed accuracy:
\[
\tilde{a}_d(t) = \frac{1}{W}\sum_{i=t-W+1}^{t} a_d(i), \quad W=30 \text{ steps}
\]

We also implement a rollback mechanism when hard-task performance drops below a threshold after entering Stage~3, the curriculum temporarily reduces hard problems until performance recovers. 

\begin{table}[t]
\centering
\small
\begin{tabular}{l|ccc}
\toprule
 & \textbf{Stage 1} & \textbf{Stage 2} & \textbf{Stage 3} \\
\midrule
\textbf{Transition trigger} & Start & Easy acc $\geq 0.7$ & Medium acc $\geq \tau_{2}$ \\
\textbf{Min steps in stage} & 0 & 10 & 30 \\
\textbf{Training mix} & Easy (100\%) & Easy (37\%) + Med (63\%) & Easy (12\%) + Med (55\%) + Hard (33\%) \\
\textbf{Observed span} & Steps 0--17 & Steps 17--47 or 17--82 & Remainder \\
\textbf{Entropy coef.} & $\lambda_\text{easy}$ & $\lambda_\text{easy}, \lambda_\text{med}$ & $\lambda_\text{easy}, \lambda_\text{med}, \lambda_\text{hard}$ \\
\midrule
\multicolumn{4}{l}{\small Default $\tau_2{=}0.3$: exits stage 2 at step 47; \quad Extended mode (best) $\tau_2{=}0.4$: exits at step 82} \\
\bottomrule
\end{tabular}
\caption{Adaptive three-stage curriculum schedule. Transition requires the smoothing window to be full before firing. The extended medium variant ($\tau_2{=}0.4$) keeps the model in stage 2 longer (until step 82), showing better medium-hard tasks performance.}
\label{tab:curriculum_stages}
\end{table}

\subsection{Difficulty-Conditioned Entropy Regularization}
For a prompt of difficulty $d$, we apply a variable entropy bonus weight $\lambda(d)$ which depends on difficulty $d$. The regularized RL objective can be written as,
$$\mathcal{L}
=
\mathcal{L}_{\text{RLOO}}
-
\lambda(d)\,
\mathbb{E}_{y\sim\pi_\theta}
\!\left[
\sum_t -\log\pi_\theta(y_t|y_{<t},x)
\right]$$
where $\mathcal{L}_{\mathrm{RLOO}}$ is the standard RLOO policy gradient loss, and the expectation term computes the average entropy of the policy's token distribution at each generation step, conditioned on the prompt and all previously generated tokens.
The regularization term in loss equation is always negative, since the two negative signs will collapse, and $log(\pi)$ is a logarithm of probability ($l<1$), which is always negative. Hence, minimizing the total loss would push that regularization to be more negative (more uncertainty $\Rightarrow$ more exploration). The higher $\lambda$ factor will encourage the training to push that uncertainty higher for more difficult examples. Table \ref{tab:entropy_configs} summarizes most useful explored entropy settings for both flat and variable entropy coefficients.

\begin{table}[t]
\centering
\small
\begin{tabular}{lccc}
\toprule
\textbf{Config} & $\lambda_\text{easy}$ & $\lambda_\text{medium}$ & $\lambda_\text{hard}$ \\
\midrule
Flat high (baseline) & $1{\times}10^{-3}$ & $1{\times}10^{-3}$ & $1{\times}10^{-3}$ \\
Flat low (baseline)  & $2{\times}10^{-4}$ & $2{\times}10^{-4}$ & $2{\times}10^{-4}$ \\
Diff ent equal med-hard (\textbf{best}) & $5{\times}10^{-5}$ & $2{\times}10^{-4}$ & $2{\times}10^{-4}$ \\
Diff ent high (Aggressive)           & $5{\times}10^{-5}$ & $2{\times}10^{-3}$ & $5{\times}10^{-3}$ \\
\bottomrule
\end{tabular}
\caption{Entropy coefficient configurations. The equal-med-hard config combined with curriculum is our best-performing setting.}
\label{tab:entropy_configs}
\end{table}

\subsection{Combined Adaptive Curriculum and Difficulty-Conditioned Entropy Regularization}

\begin{figure}[t]
    \centering
    \begin{subfigure}[t]{0.3\linewidth}
        \centering
        \includegraphics[width=\linewidth]{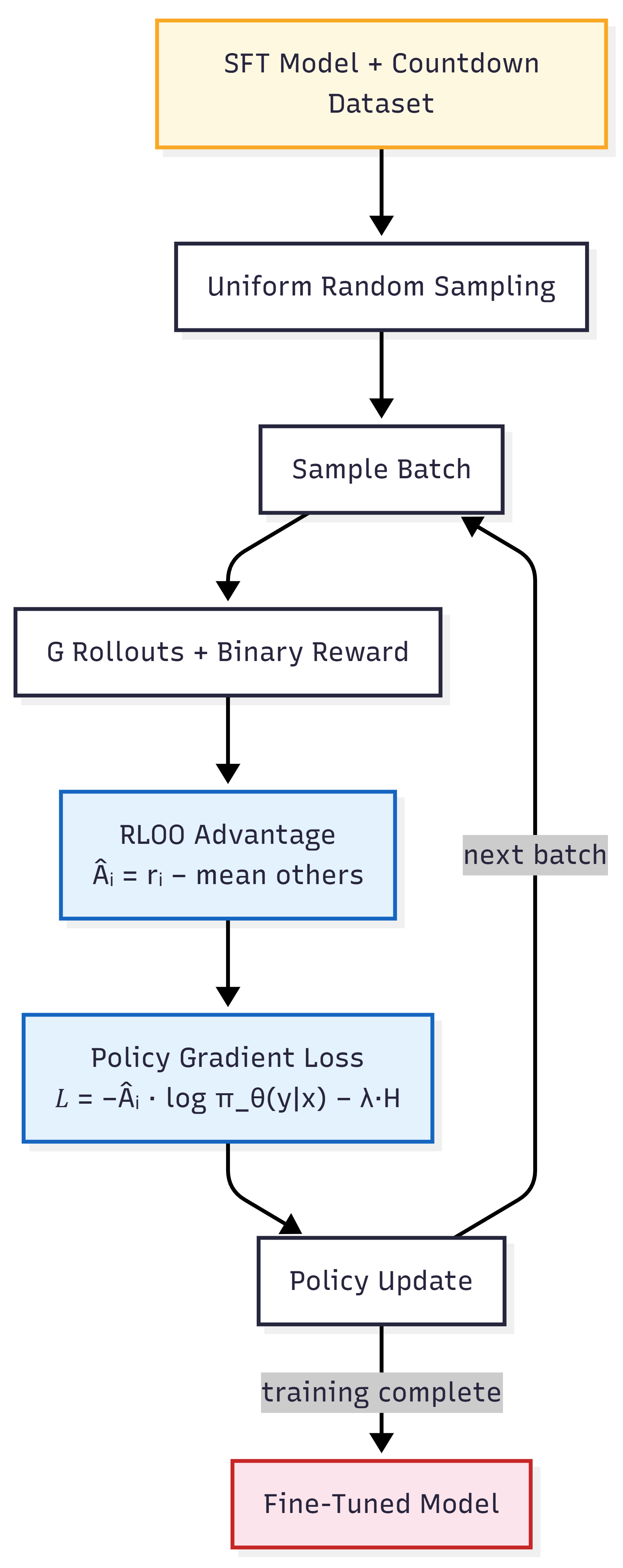}
        \caption{Base RLOO framework}
        \label{fig:base_rloo}
    \end{subfigure}
    \hspace{0.05\linewidth}
    \begin{subfigure}[t]{0.35\linewidth}
        \centering
        \includegraphics[width=\linewidth]{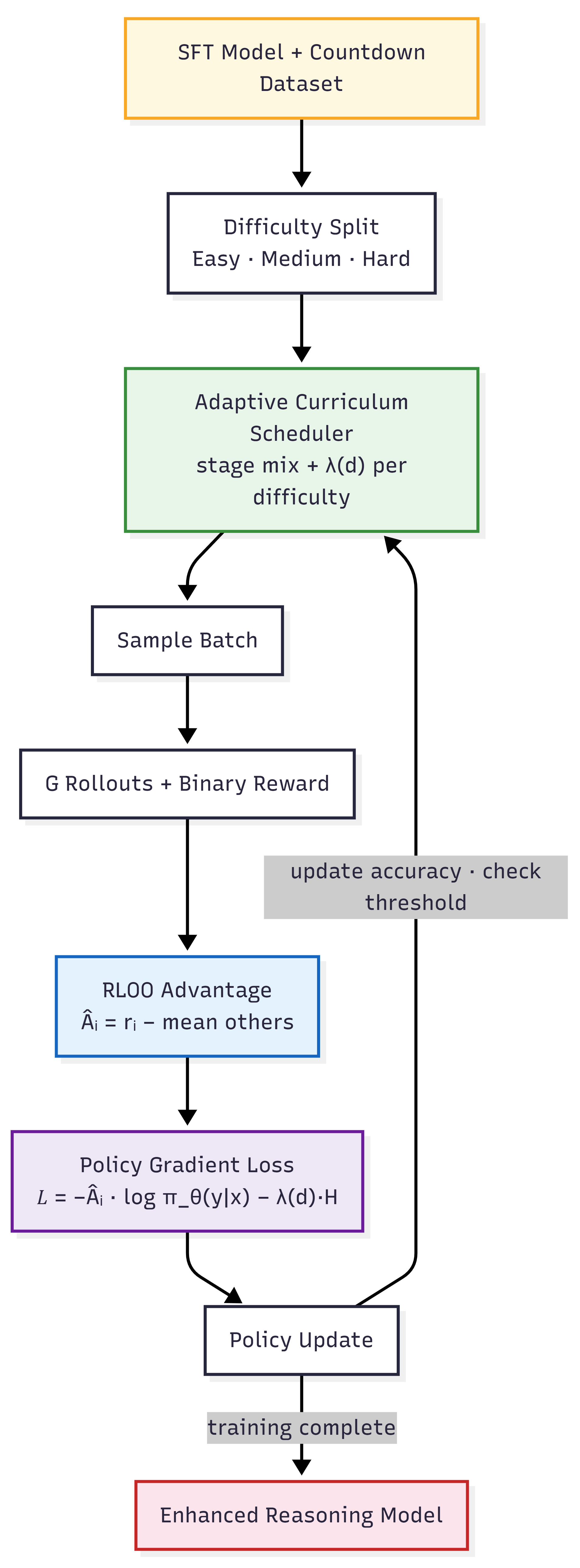}
        \caption{Combined Adaptive Curriculum and Difficulty-Conditioned Entropy Regularization RLOO framework}
        \label{fig:curr_rloo}
    \end{subfigure}
    \caption{Comparison of base RLOO and our proposed extension.}
    \label{fig:rloo_comparison}
\end{figure}

The key technical contribution we propose is to develop and experiment a single training framework where prompt difficulty can control both data sampling (gradually increase difficulty) and entropy based exploration. Figure \ref{fig:rloo_comparison} elaborates the upgraded RLOO framework versus base RLOO.

\section{Experimental Setup}
\noindent We test the independent contribution of each component through four configurations shown in table \ref{tab:ablation}. All runs use the same base model, dataset, and hyperparameters. Only curriculum and entropy settings vary.

\begin{table}
\renewcommand{\arraystretch}{1.3}
\begin{tabular}{lccp{7cm}}
\toprule
\textbf{Run} & \textbf{Curriculum} & \textbf{Diff.\ Entropy} & \textbf{Focus} \\
\midrule
Baseline        & \texttimes & \texttimes & Reference: uniform sampling, flat entropy \\
Curriculum only & \checkmark & \texttimes & Focus on effect of difficulty progression \\
Diff.\ entropy only & \texttimes & \checkmark & Isolate effect of per-difficulty exploration scaling \\
Combined        & \checkmark & \checkmark & Test the combined performance \\
\bottomrule
\end{tabular}
\caption{Summary of ablation study cases.}
\label{tab:ablation}
\end{table}
\noindent We further ablate \textbf{entropy magnitude} (conservative vs.\ aggressive) to identify boundaries where policy may collapse under aggressive entropy regularization, as shown in Table \ref{tab:entropy_configs}. In addition, we test different settings for \textbf{curriculum threshold} ($\tau_2{=}0.3$ vs.\ $0.4$) to understand effect of extended regions transitions, as detailed in Table \ref{tab:curriculum_stages}.

\section{Results}

\subsection{Performance Metrics}

We evaluate our method using two main metrics, the Pass@$k$ and the smoothed training accuracy, to 
capture both final task performance and training dynamics. In addition, we monitor 
KL divergence and importance weights as diagnostic signals to track training stability and policy 
drift throughout the RL fine-tuning.

\begin{itemize}
    \item \textbf{Pass@$k$} ($k \in \{1, 2, 4, 8, 16\}$): the fraction of test problems solved 
    within $k$ independent samples, computed separately for easy, medium, and hard sub-tasks. 
    Pass@1 measures reliability; pass@16 measures knowledge ceiling.

    \item \textbf{Smoothed training accuracy per difficulty}: rolling-window average reward over 
    the last $W{=}30$ steps for each difficulty level $d \in \{\text{easy, medium, hard}\}$, 
    used both as a curriculum trigger signal and as a measure to compare learning dynamics 
    across runs. Note that some figures are measured with smaller window (e.g., $W=5$) to better understand the training dynamics.

    \item \textbf{KL divergence}: tracks how far the learned policy deviates from the reference 
    (SFT) model throughout training, used to monitor training stability and make sure the policy 
    did not drift much from the base model.

    \item \textbf{Importance weights}: the ratio $\pi_\theta(y|x) / 
    \pi_{\mathrm{ref}}(y|x)$ between the current policy and the reference, to detect 
    distributional collapse. The large importance weights indicate that the policy 
    is generating responses very different from the SFT distribution.
\end{itemize}

\subsection{Quantitative Evaluation}

Table~\ref{tab:passatk_results} shows the main results of the pass@k. The key finding is that flat entropy tuning suffers a trade-off between reliability (pass@1) and knowledge ceiling (pass@16), whereas \textbf{our method avoids this trade-off} (achieving the highest pass@1 while fully maintaining the pass@16 ceiling),
\begin{itemize}
    \item  Flat high $\lambda$ ($10^{-3}$): strong pass@16 ceiling (medium: $70.3\%$, hard: $70.5\%$) but poor pass@1 reliability (medium: $38.2\%$, hard: $46.0\%$) due to over-exploration.
    
    \item Flat low $\lambda$ ($2{\times}10^{-4}$): improved pass@1 reliability (medium: $43.6\%$, hard: $47.6\%$) but \textbf{collapsed ceiling} (medium: $61.2\%$, hard: $67.0\%$) due to under-exploration.
    \item \textbf{Our combined method}: achieves the best pass@1 on medium ($44.7\%$) and hard ($51.2\%$), while fully maintaining the knowledge ceiling (medium: $69.9\%$, hard: $70.8\%$), which is comparable to the high-entropy baseline at pass@16.
\end{itemize}

\begin{table}[t]
\centering
\small
\begin{tabular}{lcccc}
\toprule
 & \multicolumn{2}{c}{\textbf{Medium}} & \multicolumn{2}{c}{\textbf{Hard}} \\
\cmidrule(lr){2-3} \cmidrule(lr){4-5}
\textbf{Method} & Pass@1 & Pass@16 & Pass@1 & Pass@16 \\
\midrule
Flat High $\lambda$ ($10^{-3}$)      & 38.2\% & 70.3\% & 46.0\% & 70.5\% \\
Flat Low $\lambda$ ($2{\times}10^{-4}$)  & 43.6\% & 61.2\% & 47.6\% & 67.0\% \\
Diff-Entropy Only (equal-med-hard)                    & 42.3\% & 69.1\% & 48.5\% & 68.2\% \\
Combined (Ours, $\tau_2{=}0.4$)      & \textbf{44.7\%} & \textbf{69.9\%} & \textbf{51.2\%} & \textbf{70.8\%} \\
\bottomrule
\end{tabular}
\caption{Pass@k evaluation on medium and hard difficulty subsets. Our combined method achieves the best reliability (pass@1) while fully maintaining the knowledge ceiling (pass@16), resolving the trade-off present in flat-entropy baselines.}
\label{tab:passatk_results}
\end{table}

\subsection{Qualitative Analysis}

\begin{figure}
    \centering
    \includegraphics[width=1\linewidth]{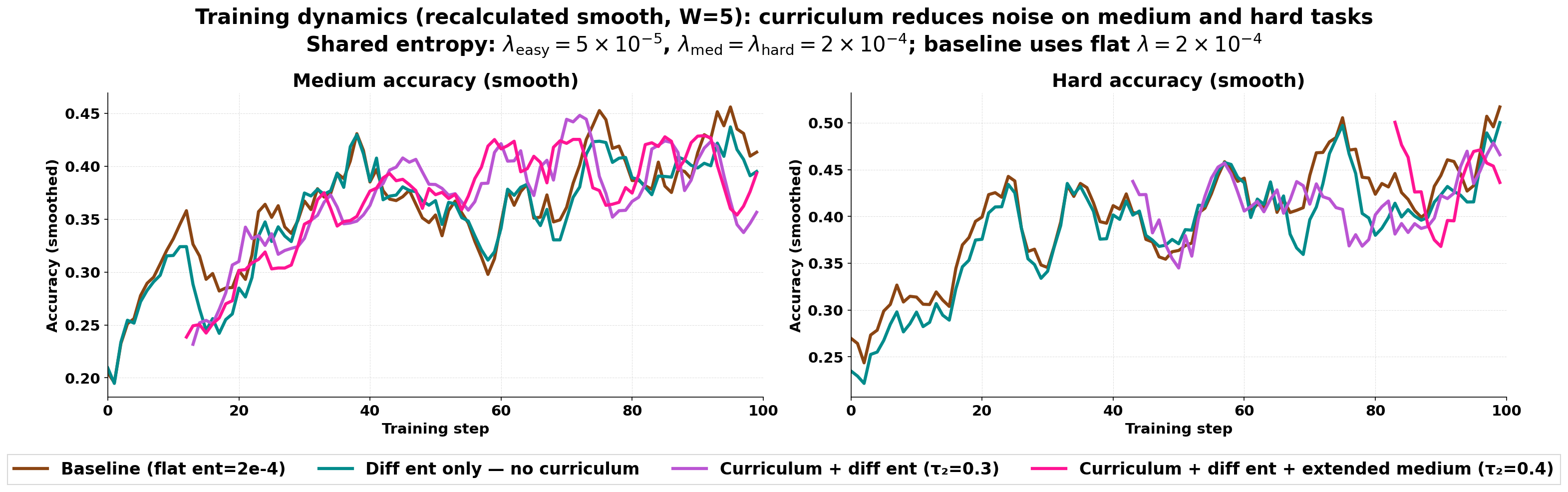}
    \caption{Smoothed training accuracy (rolling window $W{=}5$) on medium and hard problems 
    for four configurations.}
    \label{fig:training_var}
\end{figure}

\textbf{Training Dynamics:}
Figure~\ref{fig:training_var} shows smoothed training accuracy (rolling window $W{=}5$) on medium and hard problems across four configurations: (1) {Baseline flat low} ($\lambda{=}2{\times}10^{-4}$, uniform sampling), (2) {Diff-entropy only, no curriculum} ($\lambda_\text{easy}{=}5{\times}10^{-5}$, $\lambda_\text{med}{=}\lambda_\text{hard}{=}2{\times}10^{-4}$), (3) {Curriculum $\tau_2{=}0.3$} (same entropy, adaptive switching at medium accuracy ${\geq}0.3$), and (4) {Curriculum $\tau_2{=}0.4$ extended medium} (same entropy, switching delayed until medium accuracy ${\geq}0.4$).

Without curriculum, the baseline and diff-entropy-only runs show high-variance fluctuations throughout training on both medium and hard tasks. However, the curriculum runs produce clearly smoother training dynamics, confirming that gradually increasing difficulty (curriculum learning) reduces training noise. Note that for hard accuracy, curriculum runs only start after entering stage 3 (the $\tau_2{=}0.3$ run from step 47 and the $\tau_2{=}0.4$ run from step 82), meaning the comparison window is shorter and the noise-reduction benefit may be less visible for the $\tau_2{=}0.4$ run.

\begin{figure}
    \centering
    \includegraphics[width=1.0\linewidth]{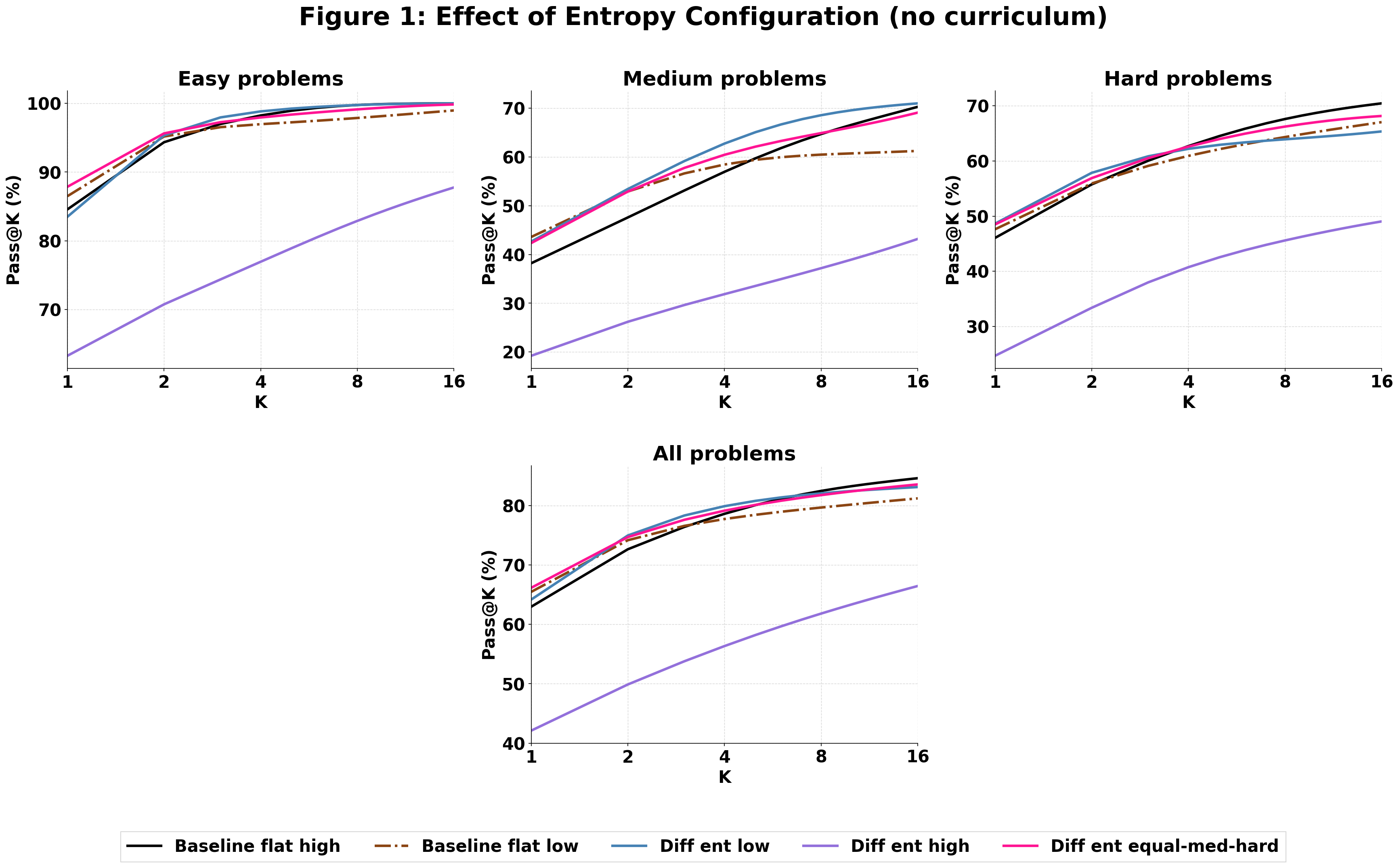}
    \caption{Pass@$k$ curves for five entropy configurations without curriculum, evaluated on 
    all, easy, medium, and hard problems. }
    \label{fig:entropy_abl}
\end{figure}

\textbf{Entropy Ablation:}
Figure~\ref{fig:entropy_abl} shows pass@k curves for five entropy configurations without curriculum. For the flat entropy baseline curves, we can clearly see the crossing of the high-$\lambda$ ($10^{-3}$) and low-$\lambda$ ($2{\times}10^{-4}$) curves, which highlights the trade-off, high entropy achieves a stronger pass@16 ceiling but poor pass@1 reliability, while low entropy improves pass@1 but collapses the ceiling. Our diff-entropy equal-mid-hard configuration ($\lambda_\text{easy}{=}5{\times}10^{-5}$, $\lambda_\text{med}{=}\lambda_\text{hard}{=}2{\times}10^{-4}$) begins above the low-$\lambda$ baseline at pass@1 and ends above the high-$\lambda$ baseline at pass@16, confirming that difficulty-conditioned entropy resolves the trade-off even without curriculum. Note that aggressive entropy settings ($\lambda_\text{hard}{=}5{\times}10^{-3}$) cause policy collapse as shown in the graphs.

\begin{figure}
    \centering
    \includegraphics[width=1.1\linewidth]{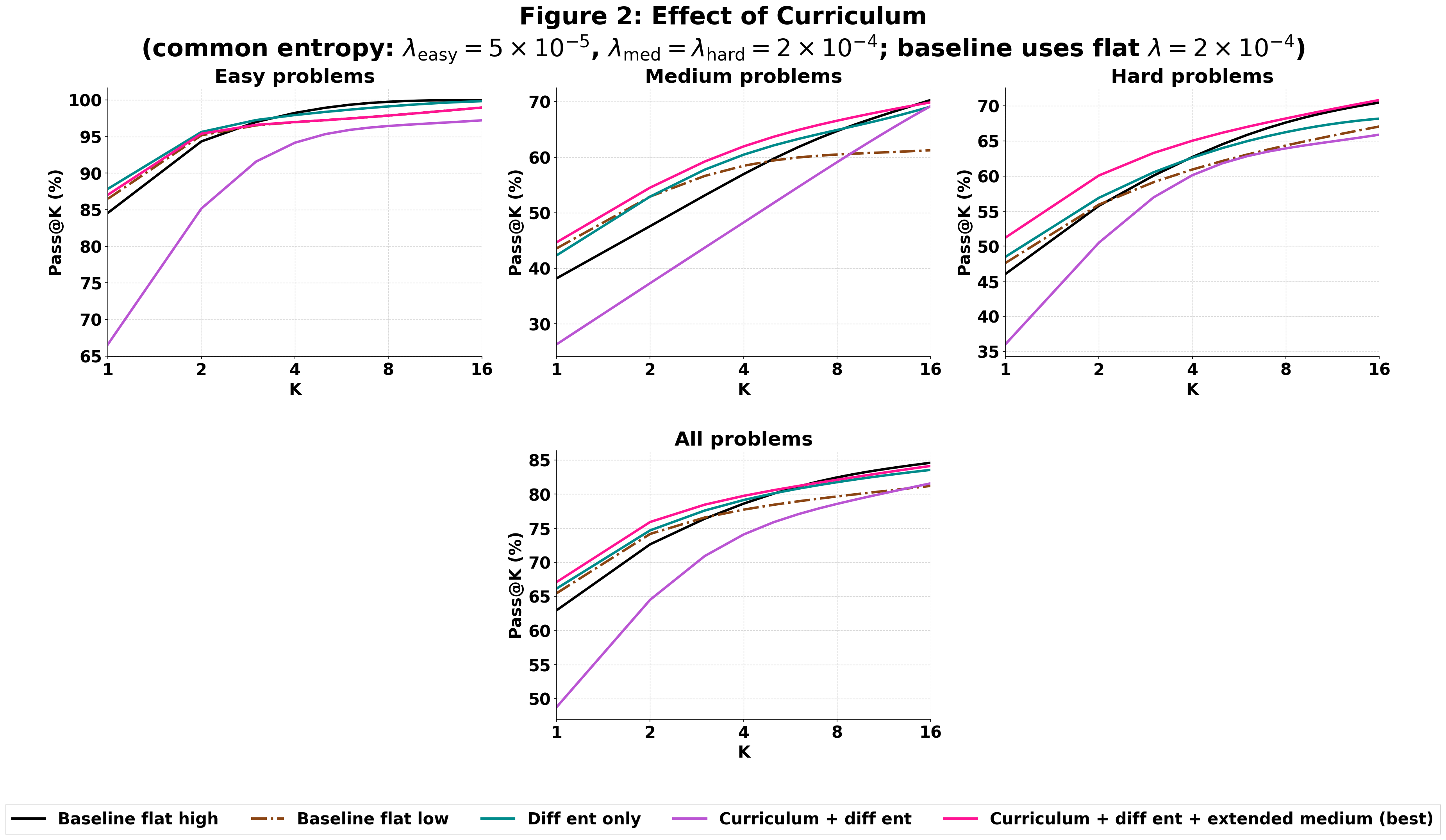}
    \caption{Pass@$k$ curves for the curriculum ablation, evaluated on all, easy, medium, and 
    hard problems.}
    \label{fig:curr_abl}
\end{figure}

\textbf{Curriculum Impact:}
Figure~\ref{fig:curr_abl} shows pass@k curves comparing the curriculum ablation. Adding curriculum to the diff-entropy configuration yields the best pass@1 across all runs while fully maintaining the pass@16 ceiling. The diff-entropy-only run (no curriculum) has already been shown to improve over both flat baselines, but the combined method pushes pass@1 further. Specifically, medium: $44.7\%$ vs $42.3\%$, hard: $51.2\%$ vs $48.5\%$, without degrading the knowledge ceiling (pass@16 medium: $69.9\%$ vs $69.1\%$, hard: $70.8\%$ vs $68.2\%$). This confirms that curriculum learning is complementing diff-entropy. Specifically, entropy adjusts exploration quality, while curriculum stabilizes training with progressive difficulty presented to the policy.

\begin{figure}
    \centering
    \includegraphics[width=1.1\linewidth]{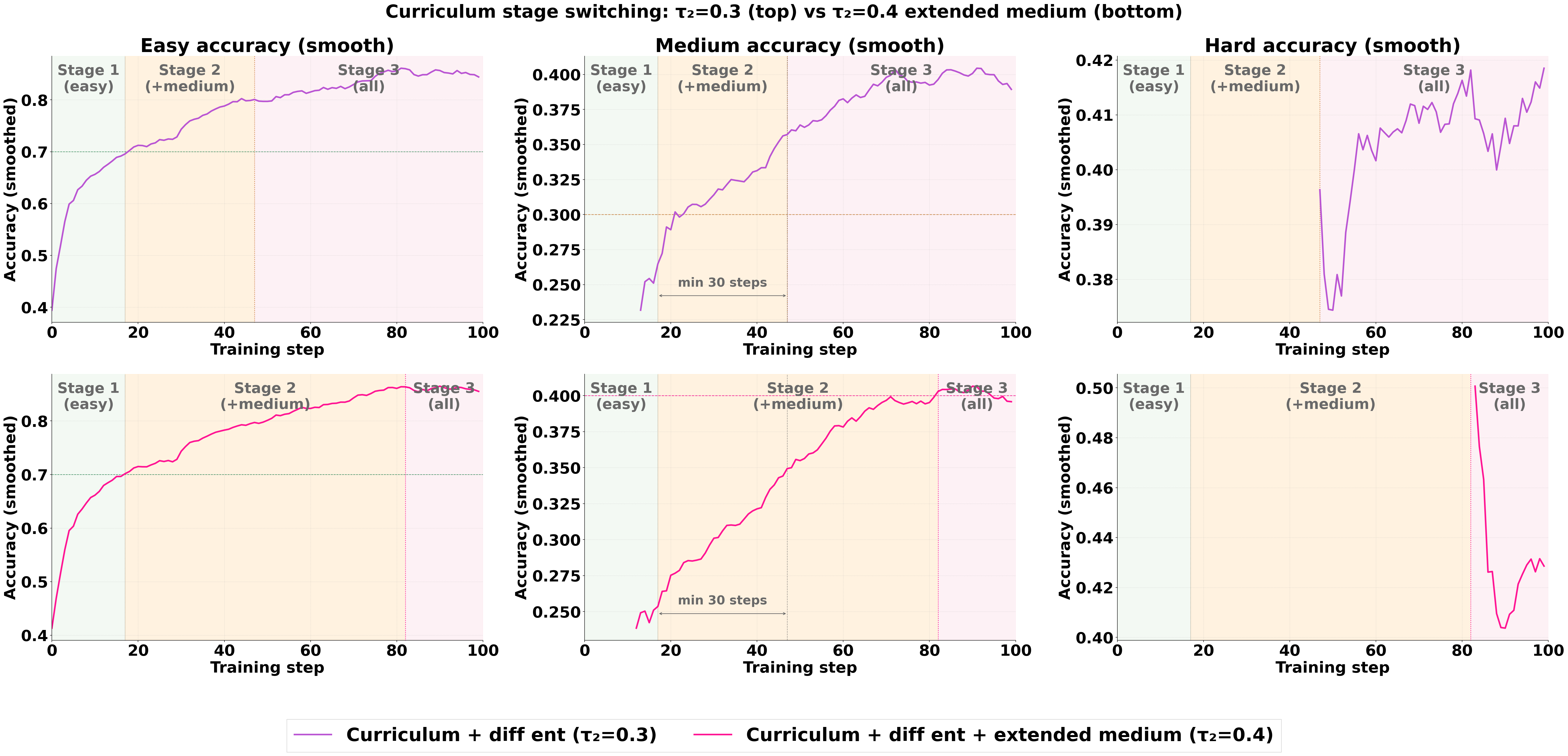}
    \caption{Curriculum stage switching for standard $\tau_2{=}0.3$ (top row) versus extended $\tau_2{=}0.4$ 
    medium (bottom row) across easy, medium, and hard accuracy.}
    \label{fig:training_ext_medium}
\end{figure}

\textbf{Extended Medium Stage:}
Figure~\ref{fig:training_ext_medium} compares the two medium curriculum threshold settings on training dynamics. Raising $\tau_2$ from 0.3 to 0.4 keeps the model in stage 2 until step 82 versus step 47, exposing it to medium problems for longer before adding hard examples. This yields stronger final accuracy on both medium and hard tasks, as reflected in the pass@k results in figure \ref{fig:curr_abl}. This reveals a key curriculum design principle: \textbf{if accuracy is still clearly improving, it is better to wait before advancing to harder problems rather than switching on a fixed threshold.}

\section{Discussion}

The results validate that combining curriculum learning with difficulty-conditioned entropy yields better RL fine-tuning than either technique alone. The difficulty conditioning of the entropy provides flexibility of exploration based on difficulty, which helps to avoid the trade-off between reliability and ceiling that flat entropy tuning could not tolerate. The curriculum component provides stable, monotonic learning progress that results in additional gain for medium and hard problems. 

In addition, the curriculum training dynamics do not show saturation until step 100, suggesting that the benefit of curriculum will scale with longer training. Another observation that running aggressive entropy ($\lambda_\text{hard}{=}5{\times}10^{-3}$) without curriculum causes policy to almost collapse, with pass@1 dropping to $\approx 1\%$ (Figure~\ref{fig:entropy_abl}). However, examining the same aggressive coefficients with curriculum learning recovers to 58.7\% pass@1, indicating that curriculum acts as a stabilizer for aggressive entropy settings.

Moreover, extending the medium stage reveals an important curriculum design principle, if accuracy is still clearly improving, it is better to wait before advancing to harder problems rather than switching early on a fixed threshold. This suggests that accuracy-based thresholds are more effective than fixed step-count switching alone, and that further tuning of the threshold parameters $\tau_1$ and $\tau_2$ is likely to yield additional gains.

Another point worth investigation is the medium-hard difficulty partitioning. Having a deeper look at figures \ref{fig:entropy_abl} and \ref{fig:curr_abl}, we notice that Pass@k on medium problems is consistently lower than on hard. Two hypothesis for this discrepancy: (a) \textbf{Inaccurate difficulty split}, as the median target value (55) may not accurately reflect arithmetic difficulty. For instance, smaller targets may impose more limited solution possibilities, making them harder to solve. (b)\textbf{Training sequence bias}, as medium problems are introduced in stage 2 when the policy is still relatively weak, while hard problems only blends in stage 3 after medium training has already enhanced the policy. Moreover, stage 3 is the final training phase, meaning the policy is most optimized at the point hard problems are evaluated, possibly overfitting the training distribution of the hard problems. Hence, investigating these two hypotheses is an interesting direction for future work, for instance, by evaluating a curriculum that introduces medium and hard problems simultaneously, or if there is a way to estimate the solution-space and use it for splitting instead of target value.

\section{Conclusion}
We proposed an RL fine-tuning approach that extends RLOO with combined adaptive curriculum learning and difficulty-conditioned entropy regularization to address sparse rewards and suboptimal exploration in hard reasoning tasks. Our key finding is that flat entropy tuning struggles with a trade-off between reliability (pass@1) and knowledge ceiling (pass@16) whereas our proposed method resolves by conditioning exploration on difficulty and stabilize training through progressive difficulty increase during training process. The combined approach achieves the best pass@1 on medium and hard sub-tasks while preserving the knowledge ceiling, with smoother training dynamics. Future work to evaluate beyond 100 training steps, refine the difficulty partitioning, explore the sensitivity of the region length ($\tau_2$) and blend ratios, possibly with more advanced automated adaptive threshold tuning.

\section{Acknowledgment}
\begin{itemize}
    \item Stanford CS224R 2025 Final Report
    \item I am so grateful to the course instructor, project mentor, and TA team for their great support and feedback throughout this project.
    \item Parts of the implementation, debugging, and visualization code were developed with the assistance of Claude Code (Anthropic).
\end{itemize}

\bibliographystyle{ACM-Reference-Format}
\bibliography{reference}

\appendix

\section{Additional Experiments}

\subsection{Large Training Runs (200 steps)}

\begin{figure}
    \centering
    \includegraphics[width=1\linewidth]{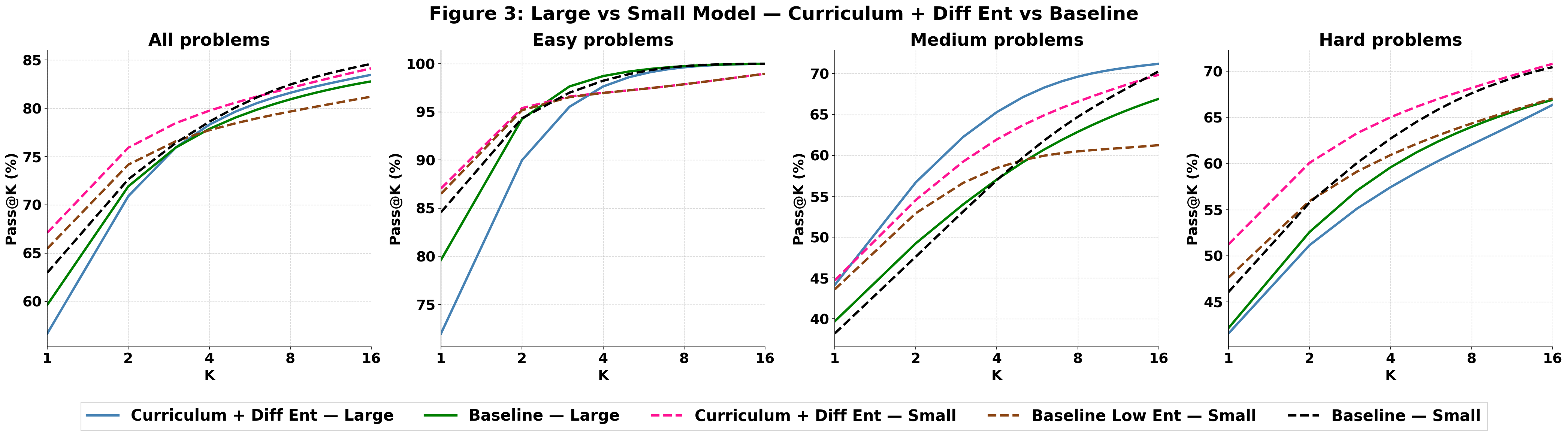}
    \caption{Pass@$k$ curves for the long runs (200 steps) versus small runs (100 steps), evaluated on all, easy, medium, and 
    hard problems.}
    \label{fig:large_pass}
\end{figure}

\begin{figure}
    \centering
    \includegraphics[width=1\linewidth]{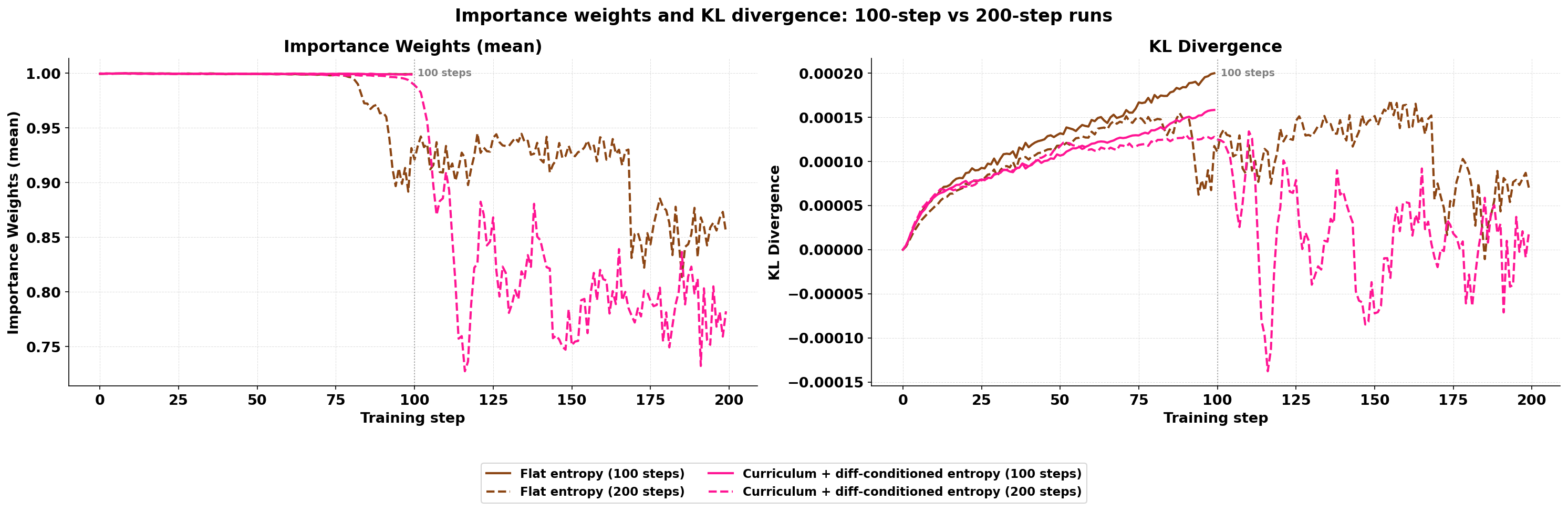}
    \caption{Importance weights (mean) and KL divergence over training for flat-entropy and
     combined curriculum + difficulty-conditioned entropy runs at 100 and 200 steps.}
    \label{fig:large_kl}
\end{figure}

We have few trials to increase the training from 100 steps to 200 steps, but since they are not solid enough, we keep them here in this section. As shown in figure \ref{fig:large_pass}
the combined mode trained for 200 steps shows a clear
pass@$K$ improvement over the 200-step flat-entropy baseline, particularly on medium and hard
problems. For example, pass@1 on medium increases from $\sim$43\% (baseline, 200 steps) to
$\sim$50\% (combined, 200 steps), with the gap maintained across all $K$ values.
However, the training dynamics shown in figure \ref{fig:large_kl} raise a reliability concern. In particular, after 100 steps we notice some divergence in the importance weights whereas by step 200 the importance
weights have dropped to 0.78 (versus $\sim$1.0 at step 100), indicating large drift compared to base model. 
This suggests the gains at 200 steps may be partly unstable as the policy has moved far
enough from its reference.
Hence, tuning is needed, possibly by introducing a clipping threshold on importance weights, or
increasing the KL coefficient $\beta$ to constrain drift.

\subsection{Sample Rollout}

In the following table \ref{tab:rollout}, we show a summary of sample rollout of combined mode at best settings.

\begin{table}[h]
\centering
\small
\begin{tabular}{p{0.92\textwidth}}
\hline
\textbf{Problem:} Numbers $\{83,\ 78,\ 1,\ 39\}$, target $= 82$ \\
\hline

\begin{minipage}{0.92\textwidth}
\begin{verbatim}
<think>
Let me try to find a way to get to 82 using these numbers.

First attempt:
83 - 78 = 5
5 + 1 = 6
6 + 39 = 45

Not helping.

Second attempt:
78 - 83 = -5
-5 + 39 = 34
83 - 34 = 49

Not working.

Third attempt:
83 - 78 = 5
5 * 39 = 195
195 - 1 = 194

Not working.

Fourth attempt:
78 / 39 = 2
83 - 2 = 81
81 + 1 = 82

This works!
</think>
<answer> (83 - (78 / 39)) + 1 </answer>
<think>
Let me verify:
78 / 39 = 2
83 - 2 = 81
81 + 1 = 82

Yes, this reaches our target of 82.
</think>
\end{verbatim}
\end{minipage}
\\
\hline

\textbf{Reward:} $1.0$ (correct)\quad
\textbf{Verification:} $78 \div 39 = 2,\quad 83 - 2 = 81,\quad 81 + 1 = \mathbf{82}\ \checkmark$ \\
\hline
\end{tabular}
\caption{Full rollout from the combined mode on a hard 4-number Countdown.}
\label{tab:rollout}
\end{table}

\section{Implementation Details}

\subsection{Code git repository}
\url{https://github.com/melgenedy/rloo_difficulty_adaptive}.

\subsection{Wandb all experiments}
\url{https://wandb.ai/melgenedy/rloo_experiments}.

\end{document}